\documentclass{article}

\PassOptionsToPackage{numbers,compress}{natbib}

\usepackage[final]{tackling_climate_workshop_style}

\usepackage[utf8]{inputenc}
\usepackage[T1]{fontenc}
\usepackage[hidelinks]{hyperref}
\usepackage{url}
\usepackage{booktabs}
\usepackage{amsfonts}
\usepackage{amsmath}
\usepackage{nicefrac}
\usepackage{microtype}
\usepackage{graphicx}
\usepackage{capt-of}
\usepackage{tabularx}
\usepackage{array}

\title{Which Floods Should We Label? Environment-Aware Event Selection for
Data-Efficient Flood Mapping}

\author{%
  Shammo Biswas \qquad Md.~Fahmid-Ul-Alam Juboraj \\
  \textbf{Md.~Golam Rabiul Alam \qquad Md.~Ashraful Alam} \\
  BRAC University, Dhaka, Bangladesh \\
  \texttt{\{shammo.biswas, md.fahmid.ul.alam.juboraj\}@g.bracu.ac.bd} \\
  \texttt{\{rabiul.alam, ashraful.alam\}@bracu.ac.bd} \\
}

\begin{document}

\maketitle

\begin{abstract}
Expert flood labels are commissioned one disaster at a time, so the choice of which events to
annotate is an upstream data-curation decision. Using the 11 hand-labeled events of Sen1Floods11
with a fixed segmentation protocol and leave-one-event-out evaluation, we first measure a large
cross-event transfer gap of $0.198$ water IoU and show that most of the remaining variation is set
by intrinsic target-event difficulty, which bounds what any selection rule can achieve. Within that
bound, we represent each candidate event by environmental descriptors computable before annotation
and select subsets by core-set coverage. At tight budgets this improves the cost--accuracy frontier:
$+0.047$ water IoU over continental stratification, 10 of 11 held-out events improved (permutation
$p = 0.032$). Training every possible two-event subset shows that this baseline is weak: it falls at
the 17th percentile of all pairs, while our selection rules fall between the 50th and 63rd. In this
pool our selection also matches the strongest accuracy baseline with 45\% fewer labeled chips;
because the rule never sees chip counts, this saving is a property of the pool rather than a
guarantee. Under matched chip budgets the advantage stays positive but is unresolved at eleven
events. Image-only SAR representations behave similarly, suggesting a broader lesson: represent
candidate events before annotation, because geographic spread is a poor proxy for useful diversity.
\end{abstract}

\section{Introduction}

Flood exposure is rising~\citep{tellman2021}, and flood mapping is an operational domain-generalization
problem: during a new disaster, the event that matters is usually one the model has never seen. Sentinel-1 C-band SAR is the operational backbone of
flood response because it is largely insensitive to cloud and illumination, and services such as
Copernicus EMS Global Flood Monitoring are built on it~\citep{wagner2026gfm}. Supervised mappers
nonetheless depend on expert masks, which require interpreting ambiguous SAR signatures against
ancillary context and are expensive to produce. Because those masks are commissioned
disaster by disaster, dataset construction is an event-level allocation problem: given several
candidate floods with imagery but no expert labels, which events should be annotated first?

A common curation heuristic is to seek geographic spread, treating distance on the map as a surrogate
for the diversity that matters, while deep active-learning methods generally select samples once a
data pool and labeling process already exist. Lee and Li~\citep{lee2024} rank patches by class
ambiguity during annotation, and GF-FloodNet~\citep{zhang2023} uses active learning within dataset
construction; both operate downstream of the decision studied here. That within-dataset accuracy does
not guarantee cross-dataset generalization is well documented~\citep{portales2025,sanjose2026}, and
Kolluru et al.~\citep{kolluru2026} report strong environment-dependent variation across 19 unseen
flood events; GFM likewise reports lower accuracy in arid
environments~\citep{wagner2026gfm}. Ratté-Fortin et al.~\citep{rattefortin2026}
relate hydro-climatic representativeness to spatial transfer. We change the decision variable rather
than the model, running standard core-set objectives~\citep{sener2018} over representations of whole
events, before any annotation exists.

\begin{figure}[t]
  \centering
  \makebox[\linewidth][c]{%
    \includegraphics[
        width=1.12\linewidth,
        trim=3 5 3 5,
        clip
    ]{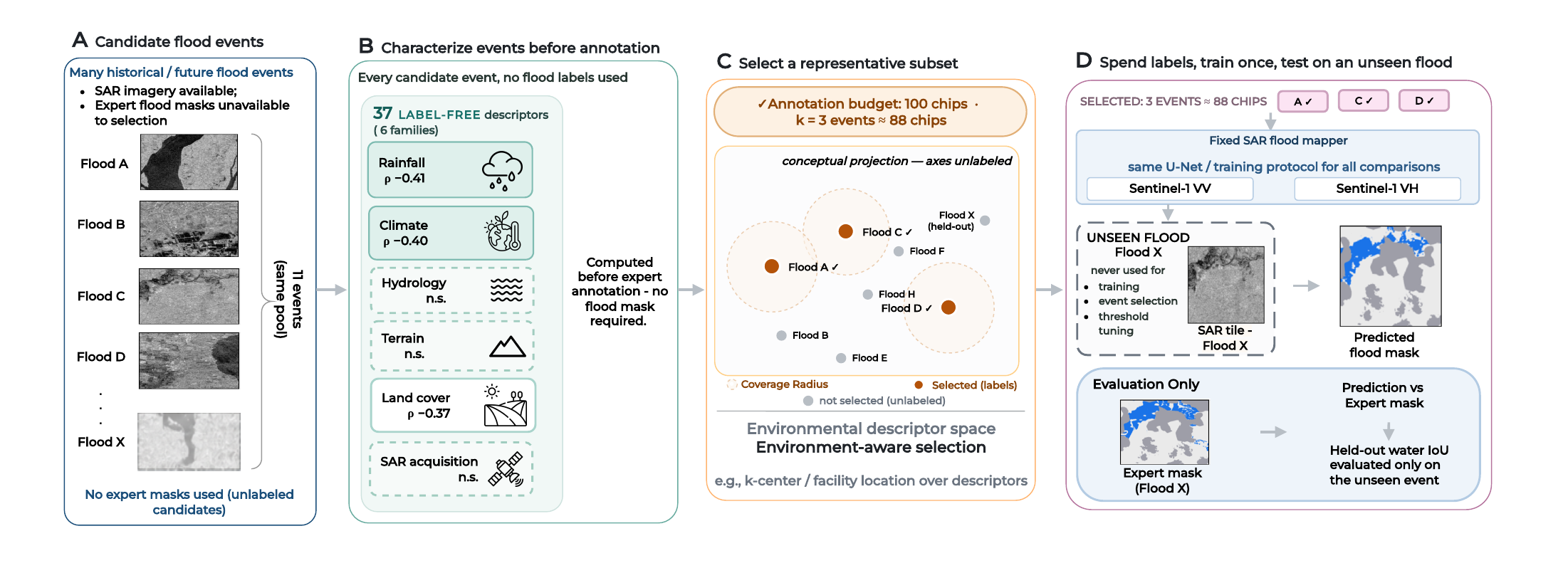}
                    }
  \caption{Pre-annotation event-selection workflow. Candidate floods are represented without expert
  masks; a representative subset is labeled under a chip budget, a fixed SAR mapper is trained, and
  performance is evaluated only on the unseen held-out flood. The procedure repeats over all 11 events.}
  \label{fig:workflow}
\end{figure}

We study this on the 11 hand-labeled events of Sen1Floods11~\citep{bonafilia2020} with a single
segmentation protocol held fixed in every run, so that only the choice of labeled events varies
(Fig.~\ref{fig:workflow}). Cross-event transfer is substantially worse than within-event evaluation
and most of its variation is driven by the target event, which bounds the value of selection. Within that bound, we represent each candidate using information available before annotation, select
a subset covering that space, and measure annotation cost in labeled chips rather than events, since
events differ 4.6$\times$ in size. Selecting representative
events gives a better observed cost--accuracy tradeoff than geographic or continental spread;
image-only representations behave similarly, and under matched chip budgets the advantage remains
positive but is not statistically resolved at eleven events. Our claim is that candidate events
should be represented before annotation; environmental descriptors are one interpretable
implementation. We introduce no new architecture and no new loss.

\section{Event selection before annotation}
\label{sec:method}

\paragraph{Data and representation.} Sen1Floods11's hand-labeled subset~\citep{bonafilia2020}: 446
chips of $512\times512$ pixels at $\sim$10\,m over 11 events, VV+VH in dB, with no-data excluded from
the loss and from every metric. Chip counts span 4.6$\times$ (Appendix~\ref{app:events}). We report
\texttt{water} IoU throughout, and \texttt{flood} IoU, with permanent water removed, in
Appendix~\ref{app:loo}. Each candidate event is represented by 37 variables in six families (Terrain,
Land cover, Hydrology, Climate, Rainfall, SAR acquisition), every one from a public source and computable before a
single expert label exists~\citep{zanaga2022,linke2019,fick2017,beck2018,funk2015,pekel2016}. No Sen1Floods11 expert mask
enters the representation or the selection rule; JRC permanent-water occurrence~\citep{pekel2016} is
a public ancillary layer, not a label-derived quantity. Distances are family-balanced (Appendix~\ref{app:distance}). The representation is not geography in disguise: over the 110
event pairs, $\rho(\text{descriptor}, \text{great-circle}) = 0.147$. As a control, we also run selection over two
representations built from the unlabeled SAR alone (Appendix~\ref{app:imagesel}).

\paragraph{Budget and selection.} Because events differ 4.6$\times$ in chip count, two strategies at
the same $k$ can commit very different amounts of annotation. We therefore report realized cost in
labeled chips for every comparison, and run two budget forms. The primary sweep fixes the event count at $k \in \{2,3,5,7\}$ and records the realized
chip cost of each selected subset, giving a cost--accuracy frontier. A secondary experiment imposes an
explicit maximum chip budget $B \in \{50,\dots,200\}$, restricting the candidate set at each greedy
step to events that still fit (Appendix~\ref{app:costbudget}). Selection strategies are
\texttt{random}, \texttt{geographic} (greedy $k$-center on great-circle distance), \texttt{continent}
and \texttt{koppen} (round-robin stratification), \texttt{largest} (label the events with most chips),
and, in representation space, core-set (\texttt{kcenter}) and facility-location (\texttt{facility}),
each also run in the Rainfall+Climate subspace. Greedy $k$-center adds the event farthest from
the selected set, targeting worst-case coverage; facility-location targets average coverage. Chip count is not an input to either
environment-aware rule in the primary sweep, so lower realized annotation cost is an outcome rather
than a built-in preference for small events. Unless otherwise stated, ``ours'' is core-set
coverage of the family-balanced descriptor space, reported as the mean of four pre-specified arms
(\texttt{kcenter} and \texttt{facility}, each on the full space and on the Rainfall+Climate
subspace; per-arm results in Appendix~\ref{app:budget}).

\paragraph{Protocol.} We hold out one event, select $k$ of the remaining 10 using only pre-annotation
information, train a U-Net with an ImageNet-initialised ResNet-50 encoder~\citep{ronneberger2015}
identical in every run, and evaluate on all chips of the held-out event, which is never touched during
training or model selection. Training length is fixed in optimizer steps rather than epochs, so
event size does not confound it. This repeats over all 11 held-out events; optimizer,
seed and compute details are in Appendix~\ref{app:impl}. The pre-specified primary comparison is
environment-aware selection against continental stratification at $k \in \{2,3\}$, paired within
held-out event with sign-flip permutation; all other baseline comparisons are secondary
(Appendix~\ref{app:efficiency}).

\section{Results}
\label{sec:results}

\paragraph{Cross-event generalization is hard and target difficulty dominates.}
The within-event transfer diagonal averages 0.655 versus 0.458 off-diagonal, so unseen-event transfer
costs $-0.198$ IoU, six times the mean seed-to-seed standard deviation (0.031). Decomposing the 110
off-diagonal cells as $M_{ij} \approx \mu + a_i + b_j$ assigns 78.6\% of variance to the test event and
8.6\% to the source; a SegFormer MiT-B2 encoder~\citep{xie2021segformer} gives 57.8\% and 17.7\% while
preserving the main orderings (Appendix~\ref{app:arch}). Across backbones, target difficulty
therefore explains 58--79\% of cross-event variation, several times the source contribution, which
bounds what any selection rule can achieve. The two hardest targets, Pakistan and Somalia (held-out
IoU 0.263 and 0.218 when trained on all ten other events), are both arid, consistent with the lower
arid-region accuracy reported for GFM~\citep{wagner2026gfm}. Residual source--target affinity still
aligns with representation distance ($\rho = -0.254$, $p = 0.011$).

\begin{figure}[t]
  \centering
  \includegraphics[width=\linewidth]{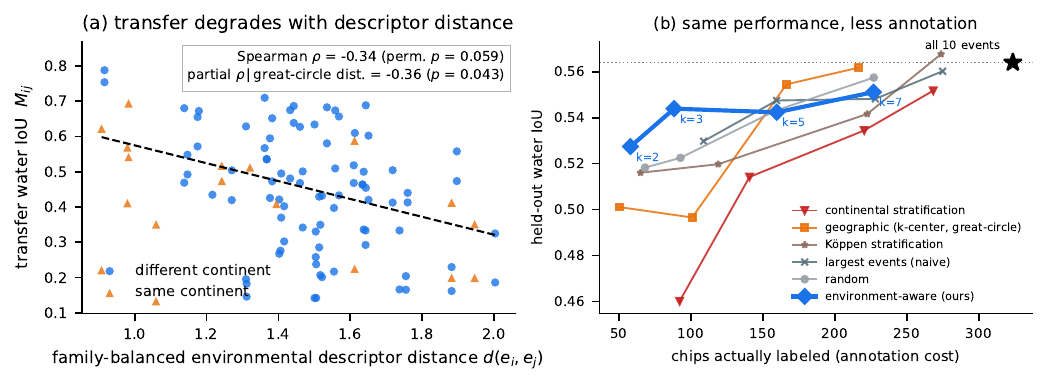}
  \caption{(a) Cross-event transfer \texttt{water} IoU $M_{ij}$ against family-balanced environmental
  descriptor distance over the 110 ordered event pairs, with a least-squares fit: transfer degrades as
  descriptor distance grows, and the association strengthens once great-circle distance is partialled
  out. (b) Held-out \texttt{water} IoU against chips actually labeled, one point per strategy and
  event budget $k \in \{2,3,5,7\}$; the star marks the all-ten-events ceiling. Equal event budgets
  buy unequal amounts of annotation, and at tight budgets environment-aware selection lies on the best
  observed cost--accuracy frontier.}
  \label{fig:hero}
\end{figure}

\paragraph{Scene representation is more informative than geography.}
Across 110 event pairs, Rainfall ($\rho = -0.407$, $p = 0.008$) and Climate ($-0.400$, $p = 0.021$)
are the families most consistently associated with transfer, while Terrain is null ($-0.028$,
$p = 0.888$) and Hydrology's wrong sign vanishes under \texttt{flood} IoU (Appendix~\ref{app:stability}). The pooled relationship
is modest ($-0.339$, $p = 0.059$; Fig.~\ref{fig:hero}a), but great-circle distance is null and the
descriptor relationship strengthens after controlling for geography ($-0.360$, $p = 0.043$). A
strictly nested arm that re-ranks families without the held-out event still beats continental
stratification by $+0.067$ IoU ($p = 0.002$), although the Rainfall+Climate pair itself is
re-selected in only 6 of 11 re-derivations (Appendix~\ref{app:stability}). The link is
within-pool: on an independent 39-event Kuro Siwo pool~\citep{bountos2024}, descriptor distance did
not predict zero-shot performance once latitude was controlled (Appendix~\ref{app:speckle}).

\paragraph{Tight-budget selection improves the cost--accuracy frontier.}
At $k \in \{2,3\}$, environment-aware selection lies on the best observed cost--accuracy frontier
(Fig.~\ref{fig:hero}b). In the pre-specified primary comparison it gains $+0.047$ water IoU over
continental stratification, with 10 of 11 held-out events improved (sign-flip permutation
$p = 0.032$), and at $k = 3$ the pooled arms are 0.020 below the all-ten-events ceiling of 0.564.
This contrast says as much about the baseline as about our method, because training all 55 two-event
subsets places each rule in the exact distribution of outcomes (Appendix~\ref{app:exhaustive}): continental
stratification sits at the 17th percentile, geographic $k$-center at the 41st, and the four descriptor
arms between the 50th and 63rd.

Table~\ref{tab:main_efficiency} keeps accuracy, annotation cost and equal-budget performance apart.
On accuracy, the largest-events rule is the strongest baseline and is effectively tied with ours
($+0.002$ IoU, $p = 0.926$). On cost, ours spends 73.3 labeled chips on average against 134.3 for
largest-events, 45\% fewer labels rather than higher accuracy; since chip count never enters the
rule, this saving is a property of this pool, not a guarantee (Appendix~\ref{app:efficiency}). Geographic $k$-center costs about the same (75.7 chips) while trailing by 0.037 IoU. On equal budgets ($B = 50$--$200$ chips), ours leads every baseline by $+0.010$ to $+0.029$ IoU,
winning 7--8 of 11 events with none resolved (Appendix~\ref{app:costbudget}), so the cost result
does not settle the equal-cost question. The
continental gap closes by $k = 5$ (Appendix~\ref{app:efficiency}).

\begin{table}[t]
  \caption{Tight-budget summary at $k \in \{2,3\}$, seed-averaged over three seeds and over the 11
  held-out events. Chips saved is relative to largest-events, the strongest accuracy baseline. Paired
  tests are in Appendix~\ref{app:efficiency}.}
  \label{tab:main_efficiency}
  \centering
  \small
  \begin{tabular}{lrrr}
    \toprule
    Strategy & Water IoU & Labeled chips & Chips saved vs largest \\
    \midrule
    Continental stratification & 0.487 & 116.5 & 13\% \\
    Geographic $k$-center      & 0.499 & 75.7  & 44\% \\
    Köppen stratification      & 0.516 & 92.1  & 31\% \\
    Random                     & 0.520 & 80.6  & 40\% \\
    Largest events             & 0.534 & 134.3 & --- \\
    \midrule
    Environment-aware (ours)   & \textbf{0.536} & \textbf{73.3} & \textbf{45\%} \\
    \bottomrule
  \end{tabular}
\end{table}

\paragraph{The representation, not the particular variables.} Selecting on the unlabeled imagery
alone works about as well: a pretrained encoder embedding reaches 0.527 and backscatter statistics
0.524 against 0.536 for the environmental descriptors, while geographic $k$-center (0.499) and
Köppen stratification (0.516) trail every scene-aware rule (Appendix~\ref{app:imagesel}). The
lesson is to represent candidate events, not to adopt one particular 37-variable set.

\section{Conclusion}
\label{sec:impact}

Operational flood mappers must generalize to unseen disasters, and the climate pathway studied here
is data curation: rank candidate events by label-free descriptors or SAR embeddings before annotation,
then spend the budget on subsets that cover deployment conditions rather than the map. Because
selection sits upstream of training, the mapper stays fixed and the labeling decision remains
auditable through representation coverage and realized chip cost. In this pool, either representation
was a better curation primitive than geographic spread, although eleven events leave effects below
about 0.065 IoU underpowered, the matched-budget advantage is unresolved, and the descriptor signal is
validated only within the pool.

Future work should repeat the protocol on larger labeled pools with enough events to settle the
matched-budget question, test a cost-aware selection objective, and reserve budget for hard arid
regimes such as Pakistan and Somalia, which are the hardest to map yet among the least useful
to label for other targets and would otherwise keep being skipped by average-return objectives.

\begin{ack}
This research was conducted at the Computer Vision and Intelligent Systems (CVIS) Lab,
Department of Computer Science and Engineering, BRAC University, and was funded by
the BRAC University RSGI 2025 research grant.
The authors declare no competing interests.
\end{ack}

\clearpage

\begin{center}
  {\large\bfseries Supplementary Material}
\end{center}
\vspace{0.5em}

\appendix

\section{Data and reproducibility}

\subsection{Per-event summary}
\label{app:events}

\begin{figure}[h]
  \centering
  \includegraphics[width=0.92\linewidth]{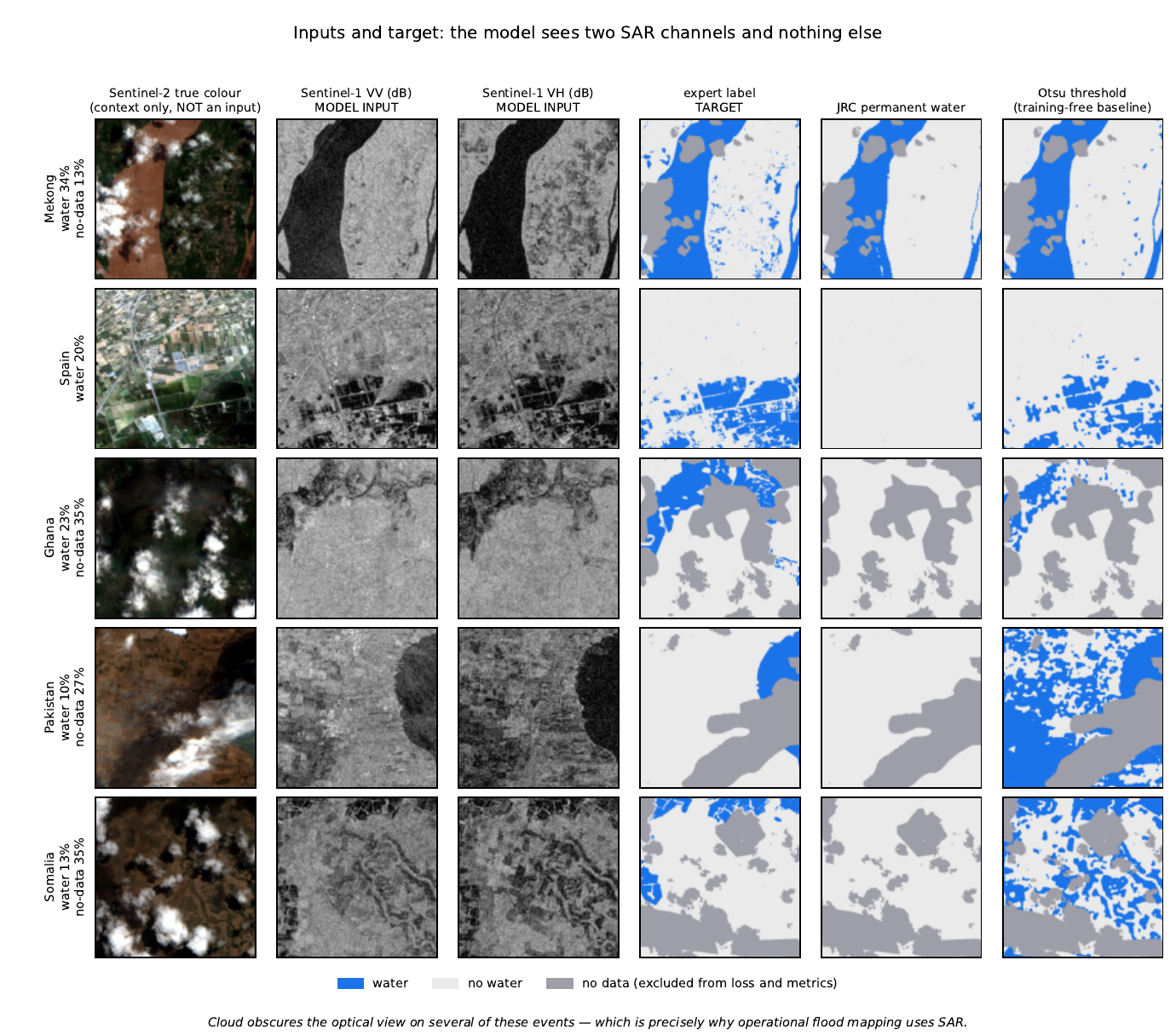}
  \caption{Five events, each shown as Sentinel-2 true colour (context only, never a model input),
  Sentinel-1 VV and VH in dB (the only model inputs), the expert label, JRC permanent water, and the
  training-free Otsu baseline. Cloud obscures the optical view on three of the five, which is why
  operational flood mapping uses SAR. Chips are selected on water content alone, never on model
  performance.}
  \label{fig:data}
\end{figure}

Table~\ref{tab:events} lists the 11 hand-labeled events. Fractions are of \emph{valid} pixels;
\texttt{flood} = label 1 $\wedge$ JRC = 0. Somalia has zero JRC permanent water, so its
\texttt{water} and \texttt{flood} IoU are identical by construction. Sentinel-1 NaN pixels are
2.15\% of all pixels and are forced to ignore. Labels take values
$\{-1\,\text{no-data}, 0, 1\}$, with $-1$ excluded from the loss and from every metric; no-data
reaches 0.34 for Ghana. Chip footprints are read from each GeoTIFF header, since the chip-geometry
file referenced in older documentation is absent from v1.1. The Sen1Floods11 metadata lists a 12th
location (Colombia) with zero hand-labeled chips; we use 11 events throughout. Figure~\ref{fig:data}
shows what the model does and does not see.

\begin{table}[h]
  \caption{The 11 hand-labeled Sen1Floods11 events. Fractions are of valid pixels; ``perm.'' is
  JRC permanent water and ``flood'' is label 1 $\wedge$ JRC = 0.}
  \label{tab:events}
  \centering
  \small
  \setlength{\tabcolsep}{2.5pt}
  \renewcommand{\arraystretch}{1.02}
  \begin{tabular}{@{}lllrrrrrr@{}}
    \toprule
    Event & ISO & Continent & Köppen & Chips & no-data & water & perm. & flood \\
    \midrule
    Mekong    & KHM & Asia          & Aw  & 30 & 0.093 & 0.241 & 0.069 & 0.172 \\
    Nigeria   & NGA & Africa        & Aw  & 18 & 0.148 & 0.236 & 0.020 & 0.216 \\
    Bolivia   & BOL & South America & Aw  & 15 & 0.282 & 0.160 & 0.011 & 0.149 \\
    Spain     & ESP & Europe        & BWh & 30 & 0.017 & 0.132 & 0.052 & 0.080 \\
    India     & IND & Asia          & Cwa & 68 & 0.161 & 0.124 & 0.024 & 0.100 \\
    Sri-Lanka & LKA & Asia          & Aw  & 42 & 0.095 & 0.118 & 0.082 & 0.036 \\
    Paraguay  & PRY & South America & Am  & 67 & 0.053 & 0.081 & 0.028 & 0.053 \\
    Pakistan  & PAK & Asia          & BWh & 28 & 0.268 & 0.075 & 0.014 & 0.061 \\
    Somalia   & SOM & Africa        & BWh & 26 & 0.212 & 0.065 & 0.000 & 0.065 \\
    Ghana     & GHA & Africa        & Aw  & 53 & 0.339 & 0.063 & 0.008 & 0.055 \\
    USA       & USA & North America & Dfa & 69 & 0.025 & 0.046 & 0.015 & 0.031 \\
    \bottomrule
  \end{tabular}
\end{table}

\subsection{Descriptor definitions and provenance}
\label{app:descriptors}

Table~\ref{tab:provenance} gives the 37 variables by family, their source, how they are reduced in
space and time, and whether they require the candidate event's SAR imagery. No variable in the
selection vector is derived from a Sen1Floods11 expert mask. JRC permanent-water occurrence is an
externally published ancillary layer~\citep{pekel2016} rather than a label-derived quantity; it is
nonetheless confined to the Hydrology family, which does not drive the main result. Köppen class, latitude, longitude, continent and
relative orbit number are excluded from the selection vector; four label-derived columns are prefixed
\texttt{POSTHOC\_} and used only for post-hoc analysis. HAND is computed with D8 routing on the
Copernicus DEM in a $0.35^{\circ}$ window; the main-channel variant at a $\sim$13.5\,km$^2$ threshold
is the discriminating one and is what ``HAND'' means elsewhere.

\begin{table}[h]
  \caption{Descriptor provenance. ``Needs SAR'' marks variables requiring the candidate event's
  Sentinel-1 scene; the other 30 need only an area of interest and a date, which is what lets the
  framework screen a disaster before imagery is ordered. No variable needs expert labels.}
  \label{tab:provenance}
  \centering
  \small
  \setlength{\tabcolsep}{2pt}
  \renewcommand{\arraystretch}{1.05}
  \begin{tabular}{@{}p{0.70in}cp{1.75in}p{1.05in}p{0.80in}c@{}}
    \toprule
    Family & $n$ & Variables & Source & Reduction &
    \multicolumn{1}{c@{}}{Needs SAR} \\
    \midrule

    Terrain & 7 &
    elevation mean and std, slope, ruggedness, two HAND variants, fraction below 5\,m &
    Copernicus DEM &
    chip mean &
    no \\

    Land cover & 7 &
    class fractions &
    WorldCover~\citep{zanaga2022} &
    chip mean &
    no \\

    Hydrology & 6 &
    permanent-water fraction, log upstream area, log discharge, river density,
    distance to major river, max Strahler order &
    JRC~\citep{pekel2016}, HydroRIVERS~\citep{linke2019} &
    chip mean &
    no \\

    Climate & 5 &
    bio1, bio4, bio12, bio15, De Martonne aridity index &
    WorldClim~\citep{fick2017} &
    chip mean &
    no \\

    Rainfall & 5 &
    event 3-day, antecedent 7- and 30-day, max 1-day in 30, wet days in 30 &
    CHIRPS daily~\citep{funk2015} &
    chip mean, event date &
    no \\

    SAR acq. & 7 &
    orbit direction, VV and VH mean and std, VH$-$VV, NaN fraction &
    Sentinel-1 GRD &
    chip mean &
    yes \\

    \bottomrule
  \end{tabular}
\end{table}

\subsection{Distance and selection algorithms}
\label{app:distance}
\paragraph{Distance.} Variables are extracted per chip and averaged to the event, since
Sen1Floods11 chips are dispersed: Pakistan's 28 chips span $1.9^{\circ}$ longitude by
$4.6^{\circ}$ latitude, so a single reduction over the dissolved AOI would describe roughly
85$\times$ more area than the model ever sees. Distances are family-balanced: $z$-scored
and averaged within family, then averaged across families equally, so that a family is not
up-weighted for having more columns. Pooled $z$-Euclidean distance changes nothing ($-0.326$ versus
$-0.339$).

\paragraph{Selection rules.} \texttt{kcenter} is greedy $k$-center, initialised at the most central
candidate event: repeatedly add the candidate event maximising the minimum distance to the already-selected set. \texttt{facility} is greedy
facility-location on the same distance. \texttt{geographic} runs greedy $k$-center on great-circle
distance between event centroids. \texttt{continent} and \texttt{koppen} assign events round-robin
over continent and Köppen class respectively, tie-broken by chip count. \texttt{largest} takes the
events with the most chips. \texttt{random} draws uniformly, reported over five draws. Under the
explicit chip budget of Appendix~\ref{app:costbudget}, each rule's candidate set is restricted at
every greedy step to events whose chip count fits in the remaining budget, and the rule's own
criterion is then applied to that restricted set. Admitting events in unconstrained order and skipping
those that do not fit degenerates to buying the smallest events whatever the rule, and returned
near-identical subsets across five strategies; it is not what we report.

\paragraph{Descriptor--transfer relationship, all variants.} Over the 110 event pairs, with
permutation over event labels for $p$ and a block bootstrap over events for CIs, since every event
appears in 20 pairs:

\begin{table}[h]
  \caption{Descriptor distance versus cross-event transfer, all variants.}
  \label{tab:distance}
  \centering
  \small
  \begin{tabular}{lccc}
    \toprule
    Predictor of transfer IoU & $\rho$ & 95\% CI & perm. $p$ \\
    \midrule
    Family-balanced descriptor distance & $-0.339$ & [$-0.573$, $+0.037$] & 0.059 \\
    \quad partial, controlling for great-circle distance & $-0.360$ & [$-0.590$, $+0.050$] & 0.043 \\
    Pooled $z$-Euclidean descriptor distance & $-0.326$ & [$-0.549$, $+0.062$] & 0.072 \\
    Great-circle distance alone & $+0.103$ & [$-0.295$, $+0.366$] & n.s. \\
    Normalised transfer $M_{ij}/M_{jj}$ vs descriptor distance & $-0.324$ & [$-0.567$, $+0.068$] & 0.048 \\
    Residual (row and column effects removed) vs distance & $-0.254$ & [$-0.529$, $+0.119$] & 0.011 \\
    \bottomrule
  \end{tabular}
\end{table}

\begin{table}[h]
  \caption{Per-family descriptor distance versus transfer IoU over 110 event pairs. Spearman $\rho$;
  CI from block bootstrap over events; $p$ from permutation over event labels.}
  \label{tab:families}
  \centering
  \small
  \begin{tabular}{lcccc}
    \toprule
    Family & $n$ & $\rho$ & 95\% CI & perm.\ $p$ \\
    \midrule
    Rainfall & 5 & $-0.407$ & [$-0.65$, $-0.00$] & 0.008 \\
    Climate & 5 & $-0.400$ & [$-0.64$, $+0.03$] & 0.021 \\
    Land cover & 7 & $-0.371$ & [$-0.61$, $+0.10$] & 0.082 \\
    SAR acq. & 7 & $-0.154$ & [$-0.46$, $+0.18$] & 0.355 \\
    Terrain & 7 & $-0.028$ & [$-0.40$, $+0.42$] & 0.888 \\
    Hydrology & 6 & $+0.226$ & [$-0.15$, $+0.49$] & 0.301 \\
    \bottomrule
  \end{tabular}
\end{table}

The raw correlation is marginal and we report it as such. It strengthens when geography is
partialled out, survives dividing out intrinsic test-event difficulty, and is at its most
statistically solid once both additive effects are removed, precisely because the dominant nuisance
effects are gone. A 37-variable ridge regression predicting $M_{ij}$ does not generalise at all
(leave-one-event-out $R^2 = -0.271$, against $-0.216$ for an intercept-only model); the only model
that generalises is a deliberately tiny one, predicted target difficulty from unlabeled imagery plus
a rainfall-and-climate distance, at $R^2 = +0.062$. A label-free separability statistic, the dB gap between the two Otsu modes of VH, ranks event
difficulty ($\rho = +0.645$ with Otsu IoU) but does not extrapolate (leave-one-event-out
$R^2 = -0.268$), so it is a screening rank rather than a predictor. Two controls came out clean: class
imbalance
does not explain transfer ($\rho = +0.288$ between absolute water-fraction difference and transfer,
the wrong sign), and annotation volume does not explain the selection result ($\rho = +0.112$ between
chips labeled and held-out IoU across all 484 selection runs).

One mechanism is worth recording as a hypothesis rather than a finding, since this study has 11 events
and no intervention: backscatter over water is set partly by surface roughness, wind and soil
moisture, which follow rainfall and climate regime, whereas terrain determines where water goes, which
the label already encodes. Testing it would need controlled variation the present design does not
have.

\begin{figure}[h]
  \centering
  \includegraphics[width=0.85\linewidth]{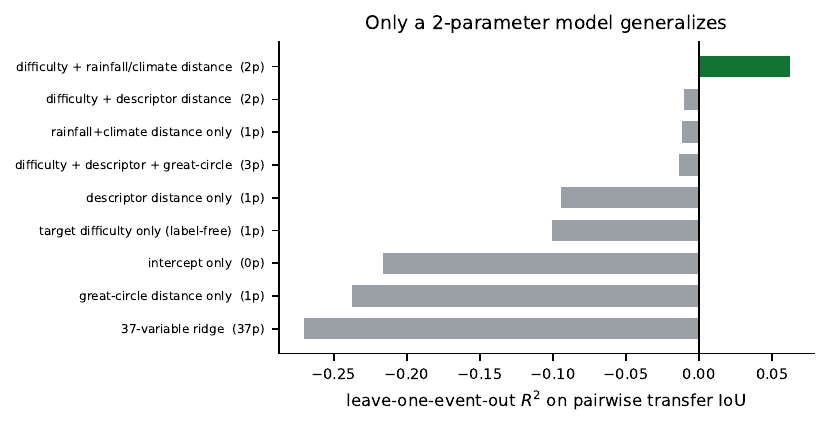}
  \caption{Leave-one-event-out $R^2$ for models predicting pairwise transfer. Only a two-parameter
  model, predicted target difficulty from unlabeled imagery plus a rainfall-and-climate distance,
  generalises at all; the full 37-variable ridge is worse than an intercept.}
  \label{fig:parsimony}
\end{figure}

\subsection{Training protocol, statistical plan and compute}
\label{app:impl}

\paragraph{Training.} U-Net with an ImageNet-initialised ResNet-50 encoder, 32.5\,M parameters; two
input channels (VV, VH) in dB clipped to $[-50, 1]$; masked BCE-with-logits (\texttt{pos\_weight}
from the training fold's own balance, capped at 10) plus soft Dice, both on valid pixels only;
AdamW at $10^{-4}$, weight decay $10^{-2}$, gradient-norm clip 5.0; 100-step warmup then cosine to
zero over 2\,000 optimizer steps, early stopping on validation IoU with patience 8 evaluations and
best-checkpoint restore; batch 8, bf16 autocast, channels-last; rotations and flips only, since
photometric jitter is not physically meaningful on backscatter; decision threshold fixed at 0.5 and
never tuned per fold; normalisation statistics from \emph{training-fold chips only}. Training length
is fixed in optimizer steps rather than epochs because events span 4.6$\times$ in chip count, so a
fixed epoch count would give larger events more gradient updates and confound event size with training
length. The official Sen1Floods11 split is chip-level within 10 events, so its test split is
in-distribution; we use it as a pipeline gate only, where this configuration reaches water IoU 0.652,
F1 0.789 and ECE 0.031.

\paragraph{Statistical analysis plan.} The primary analysis is a single pre-specified contrast:
environment-aware selection against continental stratification at $k \in \{2,3\}$, pooled over the
four descriptor arms and paired within held-out event, with sign-flip permutation over the 11 events.
All comparisons against \texttt{geographic}, \texttt{random}, \texttt{koppen} and \texttt{largest},
every per-budget cell of the explicit chip-budget experiment, and the image-only comparisons are
secondary and exploratory; they are reported with effect sizes and intervals rather than as
significance decisions. Variance shares in the two-way decomposition are the variance of each fitted
term divided by the total off-diagonal variance. They need not sum to exactly 100\% because the fitted
additive terms are not exactly orthogonal on the off-diagonal cells, which is why the reported shares
total 97.5\%.

\paragraph{Compute and reproducibility.} All experiments ran on a single NVIDIA GeForce RTX 4080
SUPER (16\,GB), about 40 GPU-hours in total. Training used non-deterministic cuDNN kernels: re-running
an identical fold moves per-event IoU by up to 0.028, comparable to the 0.031 three-seed standard
deviation, so the reported seed spread already covers run-to-run variation; exact reproduction fixes
seeds and enables deterministic kernels. All data sources are public and need no registration. CHIRPS
substitutes for GPM IMERG, at the cost of sub-daily rainfall intensity, and HydroRIVERS substitutes for
MERIT Hydro. The descriptor table, transfer matrices, selection results and per-fold metrics are
available from the authors on request.

\section{Robustness of the selection result}

\subsection{Full transfer matrix and variance decomposition}
\label{app:matrix}

Ten labeled events still leave Pakistan at 0.263 and Somalia at 0.218, so ten events are not enough
for these two.

\begin{figure}[h]
  \centering
  \includegraphics[width=0.78\linewidth]{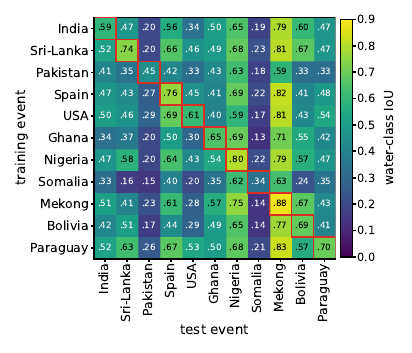}
  \caption{Cross-event transfer, \texttt{water} IoU. Rows are the training event, columns the test
  event; the outlined diagonal is within-event performance. All models share one architecture, one
  hyperparameter set and one 2\,000-step budget; cells are means over 3 seeds, mean per-cell s.d.
  0.031. The dominant structure is columnar rather than blocked: some test events are hard for every
  source, and the two-way decomposition attributes 78.6\% of the off-diagonal variance to the test
  event against 8.6\% to the source. That is what bounds the value of any event-selection rule.}
  \label{fig:matrix}
\end{figure}

\subsection{Architecture robustness}
\label{app:arch}

Repeating the transfer matrix with SegFormer MiT-B2~\citep{xie2021segformer}, a hierarchical
transformer at 24.7\,M parameters against the U-Net's 32.5\,M, changes the architecture family rather
than the capacity. It gives the same family ordering (Spearman $+0.943$ over the six families), the
same per-event leave-one-out ordering ($+0.918$, $p = 0.0001$), the same hardest targets (Somalia,
Pakistan, USA) and nearly identical mean leave-one-out performance in this 446-chip setting, 0.5633
against 0.5643. The cost of transfer is $-0.227$ against the U-Net's $-0.198$ (diagonal 0.675 against
0.655, off-diagonal 0.448 against 0.458). Per family, $\rho$ is Climate $-0.428$ against $-0.400$,
Rainfall $-0.375$ against $-0.407$, Land cover $-0.296$ against $-0.371$, SAR acquisition $-0.086$
against $-0.154$, Terrain $+0.033$ against $-0.028$ and Hydrology $+0.238$ against $+0.226$: the two
leading families swap order but the set is the same, and Terrain remains the null under both
backbones.

The variance decomposition is architecture-dependent and should not be quoted as a constant. The
U-Net gives a test-event share of 74.3\%, 75.3\% and 74.3\% on its three individual seeds and 78.6\%
on the three-seed mean, with source shares of 8.2\%, 10.8\%, 10.4\% and 8.6\%; SegFormer gives 57.8\%
test and 17.7\% source. Recomputing the U-Net decomposition per seed establishes that seed-averaging
accounts for only about four points of the difference, so the shift is architectural rather than
noise. The defensible statement is that the target event accounts for 58--79\% of the off-diagonal
variance depending on backbone, always several times the source-event term. The direction of the shift
is worth noting: with SegFormer the source share roughly doubles, meaning the choice of training event
matters more with a transformer, which widens rather than narrows the headroom available to event
selection.

\subsection{Nested descriptor-family selection}
\label{app:stability}

Re-deriving Table~\ref{tab:families} leave-one-event-out, by dropping the held-out event from both
the descriptor standardisation and the transfer matrix and ranking the six families on the remaining
90 pairs, gives a top-2 pair of Climate+Rainfall in only 6 of 11 cases (Climate+Land cover in 4,
Land cover+Rainfall in 1). The specific Rainfall+Climate metric is therefore partly pool-dependent.
What is stable is the ordering at both ends: Climate appears in the top two in
10 of 11 re-derivations and Rainfall in 7 of 11, both always negative; Land cover is always negative;
Terrain never enters the top two and its correlation ranges across $[-0.159, +0.097]$, so its sign
is not even consistent; Hydrology carries the wrong sign in all 11. This reflects the score rather than the
descriptors: recomputed against \texttt{flood} IoU, which removes permanent water from the
evaluation, the Hydrology correlation over the 110 pairs is $+0.040$ ($p = 0.84$), and $+0.018$ ($p = 0.93$) without the
JRC permanent-water variable. Hydrology is therefore null rather than reversed once permanent water is
scored out; dropping the JRC variable alone, under \texttt{water} IoU, leaves $+0.178$ ($p = 0.40$),
so the effect comes from how water is scored, not from that one descriptor.

The family ranking is derived from the transfer matrix, so the held-out target could in principle
influence the choice of subspace. To test for target leakage, we perform a strictly nested analysis: a
selection arm that re-derives the metric for each held-out event and selects from it, so nothing about
the held-out event enters the rule. Of the 44
nested configurations, 26 \texttt{kcenter} and 16 \texttt{facility} subsets are identical to the
as-run ones. Pooled over $k \in \{2,3\}$ and paired within held-out event, the nested arm beats
\texttt{continent} by $+0.067$ (permutation $p = 0.002$, 10 of 11 events won), \texttt{geographic} by
$+0.045$ ($p = 0.090$) and \texttt{random} by $+0.018$ ($p = 0.111$), which is the same pattern as the
as-run arms. Incidentally the Rainfall+Climate arms request only 21 new subsets out of 266, so the
subspace picks largely the same events as the full 37-variable space and a curator does not need all
37 descriptors. All events nonetheless come from a single pool; an independent test requires a
disaster outside it.

\subsection{Full budget curves}
\label{app:budget}

Table~\ref{tab:budget} gives mean held-out \texttt{water} IoU over the 11 held-out events at one
training seed per subset, against the $k = 10$ upper bound of 0.5641. Standard deviation across the 11
held-out events is approximately 0.19 for every cell: between-event spread dwarfs between-strategy
spread, which is why every test is paired within held-out event. \texttt{kcenter\_rc}
declining at $k = 7$ (0.5382) is a genuine non-monotonicity which, with one training seed per subset at
that budget, we attribute to noise rather than to a defect of the method. The spread across the
four arms at $k = 2$ (0.513 to 0.544) is about one seed standard deviation, so no single arm should
be read as ``the'' method, and the main text reports their mean. For future use we would designate
\texttt{kcenter} on the full family-balanced space as the single default: it needs no label-informed
subspace, and it optimises distance to the nearest selected event, which the analysis below shows to
track held-out IoU. This designation is made after seeing the results and is not used in any test reported
here.

\begin{table}[h]
  \caption{Budget curve: mean held-out \texttt{water} IoU over 11 held-out events, one seed per
  subset. The no-budget ($k = 10$) bound is 0.5641.}
  \label{tab:budget}
  \centering
  \small
  \begin{tabular}{lcccc}
    \toprule
    Strategy & $k = 2$ & $k = 3$ & $k = 5$ & $k = 7$ \\
    \midrule
    \texttt{continent}   & 0.4449 & 0.5088 & 0.5345 & 0.5518 \\
    \texttt{geographic}  & 0.5029 & 0.4946 & 0.5545 & 0.5618 \\
    \texttt{koppen}      & 0.5068 & 0.4976 & 0.5416 & 0.5677 \\
    \texttt{random}      & 0.5206 & 0.5313 & 0.5431 & 0.5575 \\
    \texttt{largest}     & 0.5312 & 0.5476 & 0.5482 & 0.5603 \\
    \texttt{facility}    & 0.5134 & 0.5485 & 0.5416 & 0.5572 \\
    \texttt{kcenter}     & 0.5319 & 0.5439 & 0.5421 & 0.5572 \\
    \texttt{facility\_rc}& 0.5339 & 0.5360 & 0.5433 & 0.5520 \\
    \texttt{kcenter\_rc} & 0.5440 & 0.5542 & 0.5424 & 0.5382 \\
    \bottomrule
  \end{tabular}
\end{table}

Seed-averaged over three seeds at $k = 2$ and $3$, the pooled descriptor arms reach 0.5274 at 58.1
labeled chips, 0.5439 at 88.5, 0.5424 at 159.7 and 0.5512 at 226.9, which are the points plotted in
Figure~\ref{fig:hero}b. Expressed as budget equivalence, \texttt{kcenter\_rc} at $k = 3$ matches
\texttt{random} at $k \approx 6.5$ and \texttt{geographic} at $k \approx 5$, and is never reached by
\texttt{continent} at $k \leq 7$. At loose budgets ($k \in \{5,7\}$) no comparison is resolved in
either direction: $+0.004$ against \texttt{continent} ($p = 0.845$), $-0.011$ against
\texttt{geographic} ($p = 0.358$), $-0.004$ against \texttt{random} ($p = 0.716$).

First, on mechanism: over the $(subset, target)$ observations, distance
from the target to the \emph{nearest} selected event predicts held-out IoU (per-target mean
$\rho = -0.304$, $p = 0.011$ in the rainfall/climate space; $-0.206$, $p = 0.014$ in the full
descriptor space), while \emph{mean} distance to the selected set does not ($-0.044$, $p = 0.40$).
The quantity $k$-center optimises is the one that matters, which is why facility-location and
$k$-center behave alike here. Second, on power: at $n = 11$ the minimum detectable effect at 80\% power
is 0.070 IoU against \texttt{continent}, 0.065 against \texttt{geographic} and 0.045 against
\texttt{random}; power at the observed effect sizes is 0.73, 0.41 and 0.13 respectively. The
geographic comparison is underpowered rather than negative: the effect is consistent in size across
seeds ($+0.039$, $+0.034$, $+0.040$), the design simply cannot resolve it at eleven events.

\subsection{Annotation efficiency and the cost--accuracy frontier}
\label{app:efficiency}

\begin{figure}[h]
  \centering
  \includegraphics[width=0.95\linewidth]{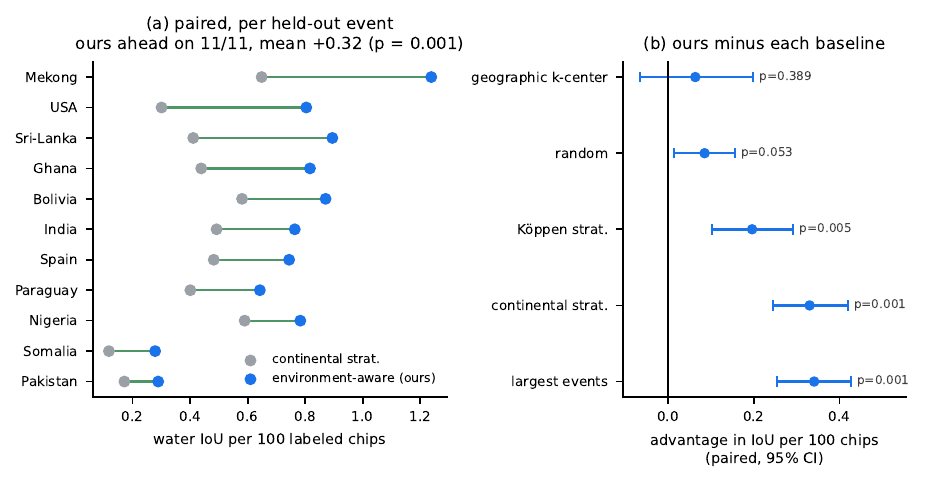}
  \caption{Annotation efficiency at $k \in \{2,3\}$, paired within held-out event, three seeds.
  (a) Held-out \texttt{water} IoU per 100 labeled chips under continental stratification and under
  environment-aware selection, one row per event; ours is ahead on all 11, mean $+0.318$ (sign-flip
  permutation $p = 0.0009$). Somalia and Pakistan sit lowest under both rules, consistent with their
  intrinsic difficulty. (b) The same advantage against each baseline, with bootstrap 95\% confidence
  intervals of the paired difference.}
  \label{fig:efficiency}
\end{figure}

At $k \in \{2,3\}$, seed-averaged over three seeds and paired within held-out event with sign-flip
permutation over the 11 events, environment-aware selection attains equal or better held-out IoU than
every baseline while labeling fewer chips, so on point estimates it dominates all five in the Pareto sense
(Table~\ref{tab:efficiency}); among the accuracy differences, only the \texttt{continent} contrast is
statistically resolved. ``Ours'' is the mean of the four descriptor arms defined in Section~\ref{sec:method}, seed-averaged
so that this table and Figure~\ref{fig:efficiency} use the same aggregation. The
\texttt{continent} contrast reported here is the pre-specified primary comparison of the main text,
$+0.047$ IoU at $p = 0.032$.

\begin{table}[h]
  \caption{Seed-averaged accuracy against annotation volume at $k \in \{2,3\}$ (three seeds).
  Paired differences are environment-aware selection minus the baseline. Only the \texttt{continent}
  contrast is pre-specified; the others are exploratory and are reported as effect sizes.}
  \label{tab:efficiency}
  \centering
  \small
  \begin{tabular}{lccc|ccc}
    \toprule
    & \multicolumn{3}{c|}{Absolute} & \multicolumn{3}{c}{Paired vs ours} \\
    Strategy & IoU & chips & IoU/100 & $\Delta$IoU ($p$) & $\Delta$eff. ($p$) & chips saved \\
    \midrule
    \texttt{continent}  & 0.487 & 116.5 & 0.418 & $+0.047$ (0.032) & $+0.318$ (0.0009) & 37\% \\
    \texttt{largest}    & 0.534 & 134.3 & 0.398 & $+0.002$ (0.926) & $+0.341$ (0.0011) & 45\% \\
    \texttt{koppen}     & 0.516 & 92.1  & 0.560 & $+0.020$ (0.350) & $+0.178$ (0.0028) & 20\% \\
    \texttt{random}     & 0.520 & 80.6  & 0.646 & $+0.015$ (0.182) & $+0.089$ (0.033)  & 9\% \\
    \texttt{geographic} & 0.499 & 75.7  & 0.659 & $+0.037$ (0.100) & $+0.059$ (0.424)  & 3\% \\
    \midrule
    ours                & 0.536 & 73.3  & 0.731 & & & \\
    \bottomrule
  \end{tabular}
\end{table}

First, \texttt{largest} is the strongest accuracy baseline in the study and is
also the rule a curator reaches for by default, since bigger events are the ones with imagery and
analyst attention already attached. It ties environment-aware selection on IoU: the seed-averaged difference is $+0.0015$
($p = 0.926$). The advantage over it is entirely in annotation volume, since it labels 83\% more
chips; this is a cost claim and not an accuracy claim. Efficiency versus \texttt{random}, however,
is now statistically resolved ($+0.089$ IoU/100 chips, $p=0.033$). Second, the efficiency gap against
\texttt{continent} is partly mechanical, since
round-robin continental stratification tends to draw the larger events; that is the point, because the
rule the field uses is expensive as well as weak.

Three cautions apply to the ratio metric. It can be gamed by selecting tiny events, which is why the
main text reports only IoU and realized chip cost and confines the ratio to this appendix. The environment-aware rule never sees chip counts, so its cost
advantage is an observed property of this pool rather than a guarantee; a cost-aware $k$-center or
facility-location objective is the natural extension and has not been run. And we deliberately do not
report a per-comparison regression adjustment to equal chip count, because at $n = 11$ it is unstable,
with two near-identical comparisons giving adjusted effects of $+0.120$ and $-0.004$; the explicit
chip-budget experiment below tests the equal-cost question directly instead.

\subsection{Explicit annotation-budget evaluation}
\label{app:costbudget}

Budgets are $B \in \{50, 75, 100, 150, 200\}$ maximum labeled chips, with the restricted-candidate
greedy rule of Appendix~\ref{app:distance}. Event sizes are indivisible, so a rule does not generally
exhaust its budget exactly. As in Table~\ref{tab:budget}, each cell uses one training seed per subset,
and ``ours'' here is the mean of the three descriptor arms that were run in this experiment
(\texttt{facility\_rc} was not). Cost counts the total chips of the selected events, which is what an
annotator labels, rather than the post-split training chips.

\begin{table}[h]
  \caption{Mean held-out \texttt{water} IoU under an explicit maximum chip budget, 11 held-out
  events, one training seed, \texttt{random} over 5 draws. Below, the mean number of events each rule can afford. The
  drop from 1.09 events at $B=50$ to 1.00 at $B=75$ is a property of size-first greedy selection, not
  a counting error: at $B=75$, \texttt{largest} first buys the biggest event that fits (USA, or India
  when USA is held out), after which no other event fits; \texttt{continent} and \texttt{koppen},
  tie-broken by chip count, return the same single event, hence the identical 0.4261. At $B=50$
  all three buy Sri-Lanka (42 chips) unless it is held out; in that fold \texttt{continent} and
  \texttt{koppen} buy Mekong + Nigeria and \texttt{largest} buys Nigeria + Spain, a 30-chip tie broken
  differently, which is the only reason \texttt{largest} differs at $B=50$.}
  \label{tab:costbudget}
  \centering
  \small
  \begin{tabular}{lccccc}
    \toprule
    Strategy & $B=50$ & $B=75$ & $B=100$ & $B=150$ & $B=200$ \\
    \midrule
    \texttt{continent}   & 0.5256 & 0.4261 & 0.5574 & 0.5318 & 0.5185 \\
    \texttt{koppen}      & 0.5256 & 0.4261 & 0.5535 & 0.5318 & 0.5312 \\
    \texttt{largest}     & 0.5294 & 0.4261 & 0.5426 & 0.5318 & 0.5312 \\
    \texttt{random}      & 0.5156 & 0.5186 & 0.5270 & 0.5426 & 0.5470 \\
    \texttt{geographic}  & 0.4825 & 0.5216 & 0.5163 & 0.5592 & 0.5345 \\
    \texttt{facility}    & 0.5525 & 0.5410 & 0.5106 & 0.5378 & 0.5504 \\
    \texttt{kcenter}     & 0.5393 & 0.5410 & 0.5220 & 0.5405 & 0.5467 \\
    \texttt{kcenter\_rc} & 0.5369 & 0.5277 & 0.5504 & 0.5543 & 0.5572 \\
    \midrule
    \multicolumn{6}{l}{\emph{mean events afforded}} \\
    \texttt{continent} / \texttt{koppen} / \texttt{largest} & 1.09 & 1.00 & 2.00 & 2.09 & 3.09 \\
    descriptor arms & 2.00 & 2.7--3.0 & 2.3--3.0 & 4.0--4.6 & 5.0--5.3 \\
    \bottomrule
  \end{tabular}
\end{table}

Pooled over all five budgets and paired within held-out event, environment-aware selection is ahead of
every baseline and none of the differences is resolved: \texttt{continent} $+0.0287$
([$-0.0005$, $+0.0614$], $p = 0.127$, 7 of 11), \texttt{largest} $+0.0284$ ([$-0.0000$, $+0.0588$],
$p = 0.123$, 8 of 11), \texttt{koppen} $+0.0269$ ($p = 0.117$, 7 of 11), \texttt{geographic}
$+0.0177$ ($p = 0.286$, 7 of 11) and \texttt{random} $+0.0104$ ($p = 0.297$, 8 of 11). Per budget:
at $B = 50$, \texttt{random} $+0.027$ ($p = 0.02$) and \texttt{geographic} $+0.060$ ($p = 0.06$),
others $+0.014$ to $+0.017$; at $B = 75$, \texttt{continent}, \texttt{koppen} and \texttt{largest} all
$+0.110$ ($p = 0.06$); at $B = 100$, \texttt{continent} $-0.030$ ($p = 0.15$); at $B = 150$ everything
within $\pm 0.015$; at $B = 200$, \texttt{continent} $+0.033$ ($p = 0.05$).

The $B = 75$ cell shows why counting events is the wrong unit: three baselines can
afford only one event and land on an identical 0.426, while the descriptor arms can afford about three
and reach 0.528 to 0.541. The $B = 100$ cell is the honest counterweight: buying more events is not uniformly
better, because two larger events can beat three smaller ones, and that event-count against
event-size trade-off is why the pooled effect is $+0.029$ rather than large. This experiment is also
the direct test of the reading that Appendix~\ref{app:efficiency}'s ratio invites, namely that equal
chips would give the same advantage. At equal budgets the advantage is positive in all five
comparisons but not statistically resolved, and the efficiency result should not be quoted as though
it settled the equal-cost question.

\subsection{Image-only event representations}
\label{app:imagesel}

Candidate events could instead be selected directly from the unlabeled Sentinel-1 imagery. Two
image-only representations test this, both feeding the same greedy $k$-center and facility-location objectives so that only the
representation differs: \texttt{sarstat}, 14 numbers describing the backscatter distribution (VV/VH
moments plus the separability family: Otsu criterion, threshold, class-mean gap, water fraction,
bimodality, histogram entropy, dark tail, speckle CV), and \texttt{encoder}, mean-pooled ImageNet
ResNet-50 features of every chip averaged to the event at 2048 dimensions.

\begin{table}[h]
  \caption{Image-only selection, mean held-out \texttt{water} IoU. Left: the budget sweep. Right: the
  head-to-head at $k \in \{2,3\}$, paired within held-out event, against the environmental
  descriptors.}
  \label{tab:imagesel}
  \centering
  \small
  \begin{tabular}{lcccc}
    \toprule
    Strategy & $k = 2$ & $k = 3$ & $k = 5$ & $k = 7$ \\
    \midrule
    \texttt{encoder\_kcenter}  & 0.5277 & 0.5362 & 0.5461 & 0.5634 \\
    \texttt{encoder\_facility} & 0.5055 & 0.5380 & 0.5502 & 0.5603 \\
    \texttt{sarstat\_kcenter}  & 0.5427 & 0.5290 & 0.5256 & 0.5494 \\
    \texttt{sarstat\_facility} & 0.5043 & 0.5191 & 0.5430 & 0.5445 \\
    \bottomrule
  \end{tabular}
  \quad
  \begin{tabular}{lccc}
    \toprule
    Representation & IoU & env $-$ this & $p$ \\
    \midrule
    environmental (ours) & 0.5382 & --- & --- \\
    image: encoder       & 0.5269 & $+0.0114$ & 0.539 \\
    image: SAR stats     & 0.5238 & $+0.0145$ & 0.605 \\
    random               & 0.5260 & $+0.0123$ & 0.407 \\
    Köppen class         & 0.5022 & $+0.0360$ & 0.342 \\
    geography            & 0.4987 & $+0.0395$ & 0.084 \\
    \bottomrule
  \end{tabular}
\end{table}

The environmental descriptors rank first but the gap to image-only selection is not defensible as a
claim: $+0.011$ against a pretrained encoder embedding at $p = 0.54$, and $+0.015$ against backscatter
statistics at $p = 0.61$. What does separate is the representation family. Every scene-aware rule is
ahead of geographic $k$-center (0.4987) and Köppen-class stratification (0.5022), which is the paper's
thesis in its more general form: representing the event at all is what matters, and the particular
choice of environmental variables is secondary. We keep the environmental descriptors as the primary
method for three reasons that survive this result. They are interpretable; they name the axis along
which a candidate event extrapolates, which an embedding cannot (Appendix~\ref{app:candidates}); and
the family-level analysis that identifies rainfall and climate is only possible with them. We do not
claim they outperform image embeddings.

\subsection{Exhaustive enumeration at $k = 2$}
\label{app:exhaustive}

At $k = 2$ the pool admits only $\binom{11}{2} = 55$ subsets, so all of them were trained and every
rule can be placed in the true distribution rather than against a sampled baseline; per held-out event
45 of the 55 are admissible. Averaged over held-out events the oracle pair reaches 0.5974, the mean
pair 0.5084 and the worst pair 0.3536, so pair choice alone spans 0.24 IoU and the headroom above an
average pair is 0.089. The best two-event subsets are Bolivia from Spain and Sri-Lanka, Mekong from
Bolivia and Paraguay, Somalia from Spain and Sri-Lanka, Pakistan from Ghana and USA, and USA from
Paraguay and Spain.

\begin{table}[h]
  \caption{Where each rule falls in the exact distribution over all 45 admissible pairs per
  held-out event. ``Oracle gap closed'' is the fraction of the distance from the mean pair to the
  oracle pair that the rule recovers; negative means it does worse than an average pair.}
  \label{tab:exhaustive}
  \centering
  \small
  \begin{tabular}{lccc}
    \toprule
    Strategy & mean IoU & percentile & oracle gap closed \\
    \midrule
    \texttt{continent}   & 0.445 & 17.4 & $-72.9\%$ \\
    \texttt{geographic}  & 0.503 & 40.8 & $-9.7\%$ \\
    \texttt{facility}    & 0.513 & 50.5 & $-5.6\%$ \\
    \texttt{kcenter}     & 0.532 & 53.1 & $+15.5\%$ \\
    \texttt{random}      & 0.521 & 56.2 & $+13.9\%$ \\
    \texttt{facility\_rc}& 0.534 & 56.6 & $+21.3\%$ \\
    \texttt{kcenter\_rc} & 0.544 & 63.0 & $+30.1\%$ \\
    \bottomrule
  \end{tabular}
\end{table}

The clearest result here concerns the baseline. Continental stratification does not merely
underperform: at the 17th percentile it is worse than 83\% of all
possible pairs, and it moves the selection 73\% of the oracle gap in the wrong direction. Forcing one
event per continent actively selects against environmental coverage, because continents are not
climate zones. Geographic $k$-center also sits below an average pair (40.8th percentile), consistent
with the paired tests: it is a reasonable rule, not a good one. The environment-aware arms land between the 50th
and 63rd percentiles. Averaged over the four arms they close about 15\% of the gap between an
average pair and the oracle pair; the best arm, \texttt{kcenter\_rc}, closes 30\%.

The exhaustive design also exposes a limitation of the random baseline. The five \texttt{random}
draws landed at the 56th percentile, above the true median, so the \texttt{random} comparison in the
primary sweep was made against an unusually strong sample. The exact expectation over all 45
admissible pairs is 0.5084, which is below every one of our strategies, and it is the fairer
reference.

\section{Diagnostics and secondary analyses}

\subsection{Leave-one-out performance and training-free baselines}
\label{app:loo}

Training on the other ten events gives, in \texttt{water} / \texttt{flood} IoU: Mekong 0.821/0.764,
Nigeria 0.805/0.789, Spain 0.680/0.536, Sri-Lanka 0.670/0.261, Bolivia 0.646/0.633, Ghana
0.604/0.571, India 0.526/0.447, USA 0.516/0.380, Paraguay 0.459/0.334, Pakistan 0.263/0.211,
Somalia 0.218/0.218. Sri-Lanka's low \texttt{flood} IoU reflects its composition: 8.2\% permanent
water out of 11.8\% total water, so only 3.6\% of pixels are flood water.

Adding the held-out event to its own training pool roughly doubles performance on the two hardest
targets (Pakistan $0.263\!\rightarrow\!0.438$, Somalia $0.218\!\rightarrow\!0.397$) while changing
almost nothing where coverage already exists (Nigeria $0.805\!\rightarrow\!0.816$). Training-free
baselines give mean water IoU 0.515 for the shipped Otsu masks and 0.460 for a single global VH
threshold at $-23.75$\,dB fitted on the official train split. Otsu is worst on Pakistan (0.152) and
Somalia (0.151), the same two events the deep model fails on, and best on Mekong (0.780) and Bolivia
(0.718). Its per-event IoU correlates $+0.782$ ($p = 0.004$) with the within-event diagonal and
$+0.809$ ($p = 0.003$) with mean cross-event IoU. Since Otsu involves no training, this separates
``this event is hard for anybody'' from ``the model was trained elsewhere'' and corroborates the
test-event share of the variance decomposition by an independent route.

\begin{figure}[h]
  \centering
  \includegraphics[width=0.72\linewidth]{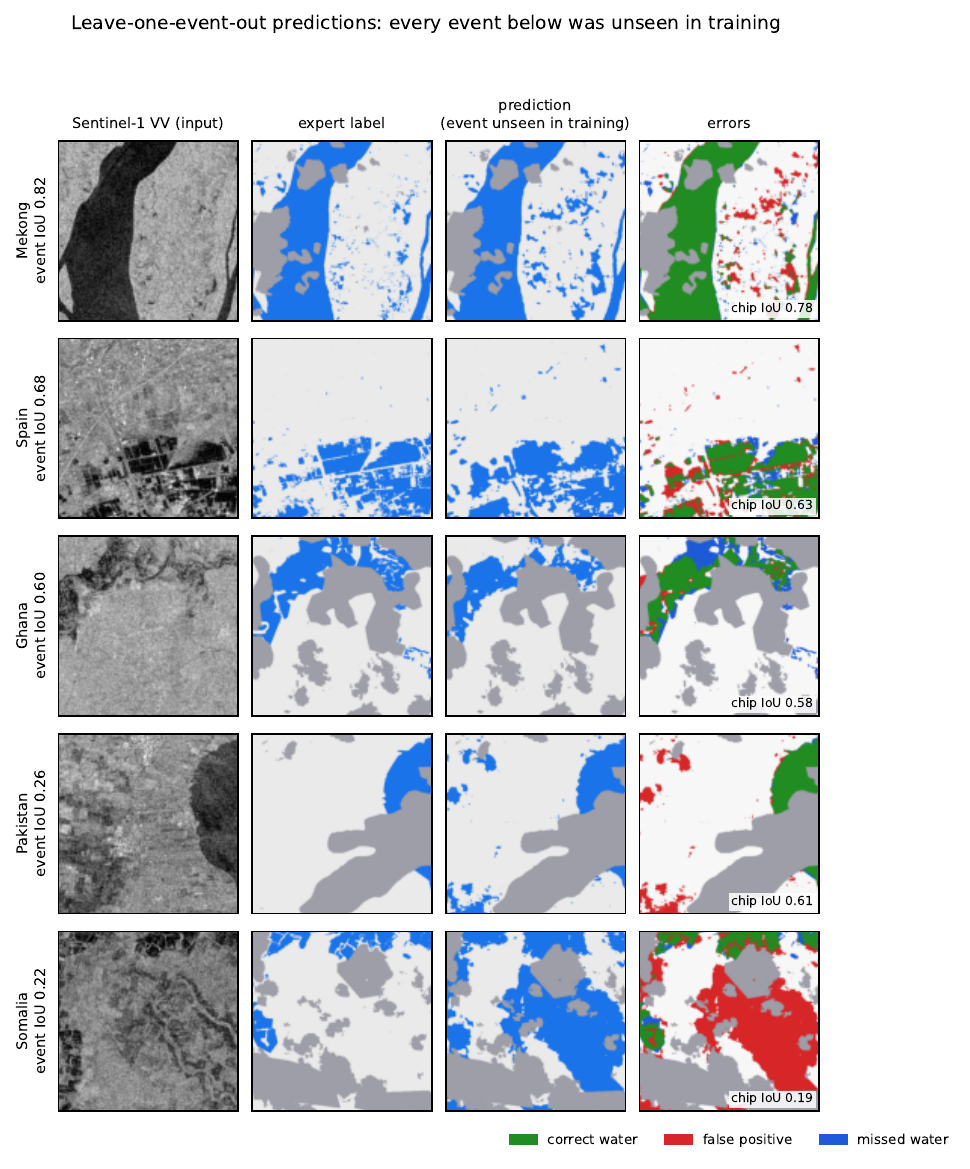}
  \caption{Leave-one-out predictions on unseen events, ordered easiest to hardest, with TP/FP/FN
  error maps and a single shared legend. Somalia's failure is almost entirely false positive: an arid
  scene with no permanent water and weak water/land contrast.}
  \label{fig:predictions}
\end{figure}

\begin{figure}[h]
  \centering
  \includegraphics[width=0.85\linewidth]{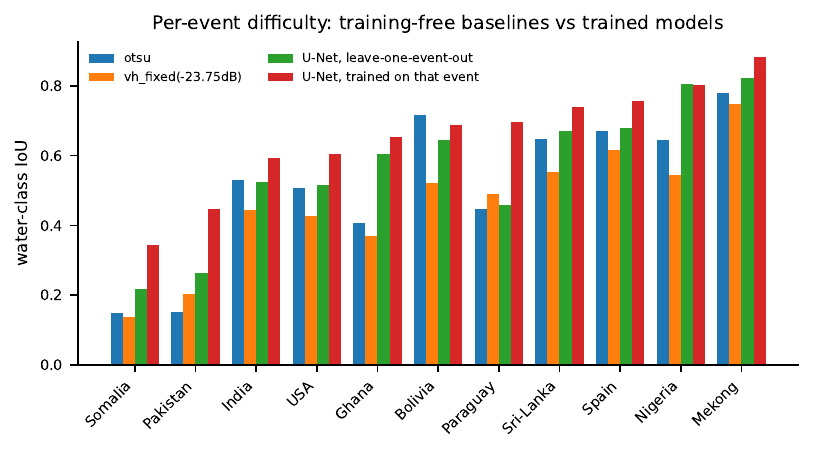}
  \caption{Training-free baselines per event against the learned model. The events hardest for Otsu
  are the events hardest for every trained model, which is what the variance decomposition predicts.}
  \label{fig:baselines}
\end{figure}

\subsection{Per-event marginal annotation value}
\label{app:value}

Pooling 278 distinct subsets and 1\,966 held-out $(subset, event)$ evaluations, we fit
$\mathrm{IoU}(S,j) = \alpha + \gamma|S| + \sum_i \beta_i \mathbf{1}[i \in S]$ by ridge regression
over every fold whose training set excludes target $j$, and read $\beta_i$ as event $i$'s marginal
value. The ranking (mean $\Delta$IoU across targets; chip-count-controlled variant in brackets) is
Paraguay $+0.019$ [$+0.018$], Mekong $+0.017$ [$+0.017$], USA $+0.013$ [$+0.012$], Nigeria $+0.012$
[$+0.013$], Sri-Lanka $+0.009$ [$+0.009$], Spain $+0.009$ [$+0.009$], Bolivia $+0.002$ [$+0.003$],
India $-0.007$ [$-0.008$], Pakistan $-0.013$ [$-0.012$], Ghana $-0.018$ [$-0.019$], Somalia
$-0.031$ [$-0.030$].

The direct test uses only folds already trained: every pair $(S, S\cup\{i\})$ with both subsets
trained, 214 matched pairs, evaluated on every target not in $S\cup\{i\}$, with the target
event as the unit of analysis and sign-flip permutation over targets. The average effect of adding
any event is $+0.0325$ IoU. Somalia ($-0.011$, $p = 0.361$) and Ghana ($-0.016$, $p = 0.192$) have
negative absolute effects but neither is resolved, and Pakistan is positive ($+0.016$), so no event
was shown to be actively harmful. What \emph{is} significant is that Somalia and Ghana return far less
than a typical addition ($-0.046$ and $-0.049$ relative, $p = 0.006$ and $0.008$; Ghana improves only
2 of 10 targets). Spearman between the matched deltas and the ridge estimates is $+0.936$, so the
cheap pooled model recovers the same ordering as the expensive direct test. Descriptor proximity does
\emph{not} significantly predict marginal value on the full pool (rainfall+climate distance
$\rho = -0.189$, $p = 0.121$), so we report that link as suggestive only.

The equity consequence referenced in the main text is that Pakistan and Somalia are simultaneously the
hardest events to deploy on (leave-one-out IoU 0.263 and 0.218) and among the least valuable to label
for anywhere else. This reproduces, from labeled data, the arid-environment weakness reported for
GFM~\citep{wagner2026gfm}. What most helps Somalia is Sri-Lanka ($+0.030$) and Spain ($+0.024$), Spain
being the only other arid event in the pool and on a different continent, so the representation
identifies a useful analogue that geographic spread would not.

\begin{figure}[h]
  \centering
  \includegraphics[width=0.95\linewidth]{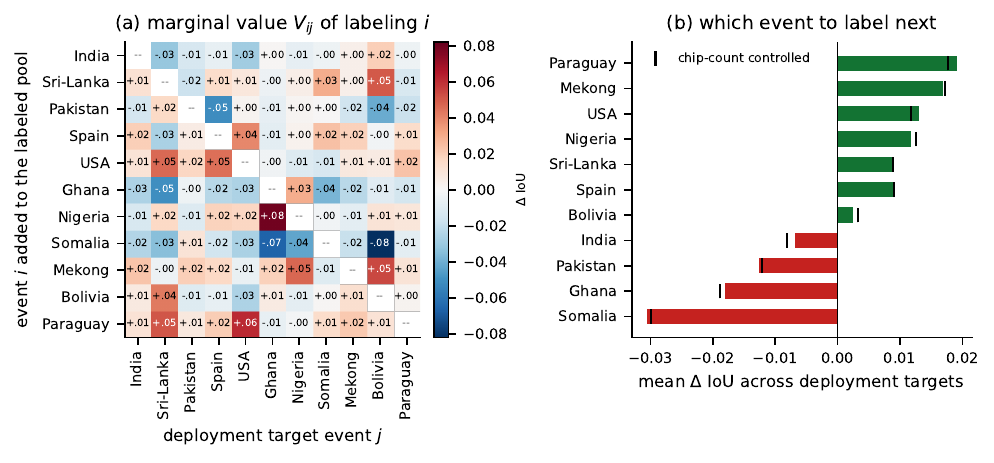}
  \caption{(a) Marginal value $V_{ij}$ of adding event $i$ to the labeled pool, per deployment
  target $j$, on a diverging scale centred at zero with both axes sorted by mean marginal value.
  (b) Mean across targets, the ``label this next'' ranking; black ticks give the chip-count-controlled
  variant, which is essentially identical, so the ranking is not a chip-count artifact.}
  \label{fig:value}
\end{figure}

\subsection{Out-of-pool evaluation}
\label{app:speckle}

On 39 independently curated events with at least 20 chips from a public redistribution of Kuro
Siwo~\citep{bountos2024}, naive zero-shot transfer of the all-event Sen1Floods11 model gives mean
water IoU 0.046, with precision 0.72 and recall 0.049: the model barely predicts water at all. Two
preprocessing incompatibilities account for most of the collapse. Kuro Siwo is EPSG:3857 at a 10\,m
Mercator pixel, so true ground sampling is $10\cos(\text{lat})$\,m, and
$\rho(|\text{lat}|, \text{IoU}) = -0.640$ with every event above $42^{\circ}$ scoring exactly zero.
It has also been speckle-filtered to a local coefficient of variation of 0.154 against
Sen1Floods11's 0.437, and high precision with near-zero recall is the signature of a texture-reliant
model on smoothed input. Correcting ground sampling barely helped; harmonising texture, by retraining
once on 5$\times$5-multilooked Sen1Floods11, raised mean zero-shot IoU from 0.046 to 0.351, with
individual events reaching 0.65 to 0.74, while the multilooked model still scores 0.648 on
Sen1Floods11 against 0.670 unfiltered. The operational recommendation is to harmonise speckle
statistics between training and deployment imagery before attributing a failure to environmental
shift. A full radiometric and ground-sampling analysis is outside the scope of this paper.

With that working model, the descriptor hypothesis does \emph{not} replicate out of pool. Absolute
latitude predicts zero-shot IoU at $\rho = -0.592$ ($p = 0.0001$); mean rainfall+climate distance to
the labeled pool reaches $\rho = -0.357$ ($p = 0.026$) but falls to $-0.175$ ($p = 0.286$) once
latitude is partialled out, and the nearest-neighbour version falls to $-0.003$. The two events
furthest from the pool have among the highest IoU. A single trivially available number therefore
predicts out-of-pool performance better than descriptor distance. Two qualifications bound this
result: only Rainfall and Climate were computed for these events, so this
tests the Rainfall+Climate metric rather than the full 37-variable space, and residual domain gap
beyond texture and scale is not ruled out at mean IoU 0.35. The conclusion we draw is a scoping one:
the representations are useful for within-pool training-set selection, where they are measured
directly, and are not validated as a universal deployment-failure score.

\subsection{Descriptor distance as a deployment predictor}
\label{app:reliability}

\begin{figure}[h]
  \centering
  \includegraphics[width=0.75\linewidth]{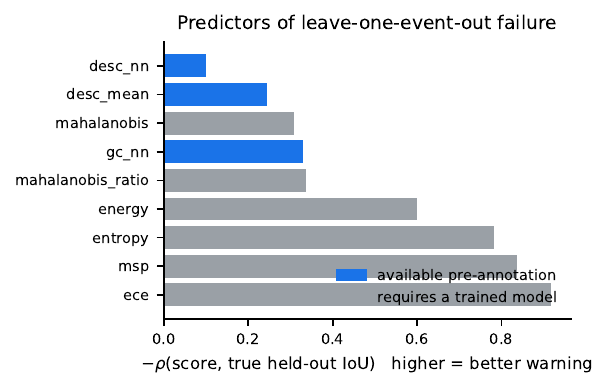}
  \caption{Predictors of true leave-one-out IoU across the 11 events, grouped explicitly into
  quantities available before annotation and quantities requiring a trained model or labels on the
  target. Pre-annotation descriptor distance is the weakest tested; post-hoc confidence scores predict
  it well but are unavailable at the moment the annotation decision is made.}
  \label{fig:reliability}
\end{figure}

We tested whether representation distance to the labeled pool warns, before annotation, that a model
will fail on a given event, and found that it does not. Ranked by Spearman correlation with true leave-one-out IoU
across the 11 events, expected calibration error reaches $-0.918$ and maximum softmax probability
$-0.836$, but both need either labels or a trained model on the target. Among the pre-annotation
predictors, great-circle distance to the nearest training event reaches $-0.330$ ($p = 0.322$), mean
descriptor distance $-0.245$ ($p = 0.467$) and nearest-neighbour descriptor distance $-0.101$
($p = 0.768$, AUROC 0.417 for the failure label IoU $< 0.4$, which is at chance). Descriptor
distance is the weakest predictor tested (Fig.~\ref{fig:reliability}). The explanation is consistent
with the rest of the paper: leave-one-out IoU is dominated by intrinsic target difficulty, which
distance to the pool is not designed to measure. Selecting a training set and forecasting a deployment
failure are different problems, and these representations address only the first.

\subsection{Candidate-event screening}
\label{app:candidates}

Thirty of the 37 descriptors need only an area of interest and a date, so the framework runs on a
live disaster the day it happens. This is a \emph{coverage} diagnostic and not a performance
prediction: it answers which part of the representation space a candidate occupies that the labeled
pool does not, and Appendix~\ref{app:reliability} shows it does not answer whether a model will fail
there. Two documented candidate events illustrate the audit. A Nepal (Bagmati/Kathmandu, 2024-09-28)
and a Bangladesh (Sylhet, 2022-06-18) event sit 4.33 and 3.50 from their nearest labeled analogue,
against a maximum distance of 2.06 between \emph{any two} labeled events, and fall outside the pool's
observed range on 16 of 29 and 14 of 30 axes respectively. Per-family distance, as a multiple of the
pool's own diameter in that family:

\begin{table}[h]
  \caption{Candidate-event extrapolation by descriptor family, as a multiple of the labeled pool's
  own diameter in that family. These are coverage diagnostics, not predicted performance.}
  \label{tab:candidates}
  \centering
  \small
  \begin{tabular}{lccc}
    \toprule
    Family & Nepal (Bagmati) & Bangladesh (Sylhet) & Associated with transfer? \\
    \midrule
    Terrain    & 2.90 & 0.28 & no \\
    Land cover & 0.43 & 1.55 & marginal \\
    Hydrology  & 0.59 & 0.37 & no \\
    Climate    & 0.34 & 0.47 & yes \\
    Rainfall   & 1.03 & 2.02 & yes, strongest \\
    \bottomrule
  \end{tabular}
\end{table}

Nepal is the sharper test of the terrain null: a 2.9$\times$ terrain outlier
(\texttt{slope\_mean} $14.98^{\circ}$ against a pool maximum of $5.95^{\circ}$, elevation 1427\,m
against 296\,m, main-channel HAND 120\,m against 54\,m, and no river reach draining more than
1\,000\,km$^2$, a small-basin signature all 11 labeled events lack) on the family we measure as
irrelevant inside this pool. Bangladesh extrapolates 2.0$\times$ on Rainfall and 1.6$\times$ on Land
cover while sitting inside the pool on Terrain, which makes it the more informative addition on the
families that carry signal here. Standardisation uses pool-only statistics; including the candidate
lets an outlier inflate the standard deviation and shrink its own distance, which read Nepal at 1.80
rather than 4.33.

We did not evaluate on either event, and no public labeled SAR dataset contains one. Neither
Sen1Floods11's 11 events nor the independent 39-event pool has any event in the Himalayan band. The
nearest real measurement is the Himalayan-fed Ganges floodplain immediately downstream, at
$85.6^{\circ}$E, $25.6^{\circ}$N in September 2019, where our harmonised Sen1Floods11 model scores
zero-shot water IoU 0.598, among the highest of the 39. The downstream floodplain transfers well; it
is the upstream mountain regime that no labeled event covers, and establishing what happens there
needs Sentinel-1 access plus expert labels, which is the scarce resource this paper is about.

\begin{figure}[h]
  \centering
  \includegraphics[width=0.6\linewidth]{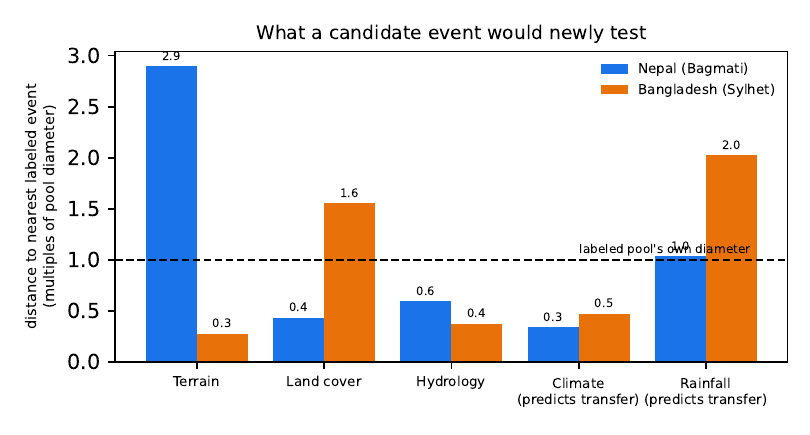}
  \caption{Two candidate events screened against the labeled pool using only an area of interest and
  a date. Both sit further from their nearest labeled analogue than any two labeled events are from
  each other. This is an extrapolation diagnostic, not a validated performance prediction.}
  \label{fig:candidates}
\end{figure}

\begin{figure}[h]
  \centering
  \includegraphics[width=0.95\linewidth]{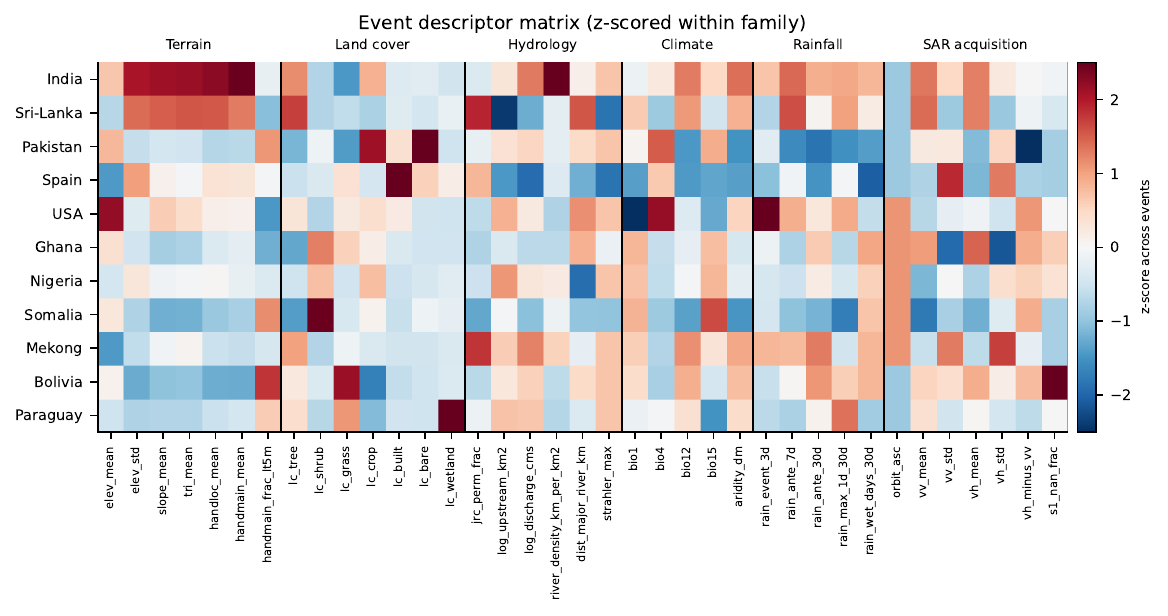}
  \caption{The released descriptor table, 11 events by 37 label-free variables, $z$-scored within
  family, with family headers above each block and shortened variable names; the full dictionary is
  in Table~\ref{tab:provenance}. Every column is computable before a single expert label exists.}
  \label{fig:descmatrix}
\end{figure}

\end{document}